\documentclass[sigconf,nonacm]{acmart}

\setcopyright{none}
\renewcommand\footnotetextcopyrightpermission[1]{}

\acmYear{2026}
\copyrightyear{2026}

\usepackage[utf8]{inputenc}
\usepackage{booktabs} 
\usepackage{tabularx} 
\usepackage{caption}
\usepackage{graphicx}
\usepackage[normalem]{ulem}
\usepackage{makecell}
\usepackage{xspace}
\usepackage{multirow}
\usepackage{cleveref} 
\usepackage{lipsum}
\usepackage{enumitem}
\usepackage{amsmath}
\usepackage{float}
\usepackage{adjustbox}
\setlist[itemize]{noitemsep, topsep=0pt}
\usepackage{subcaption}
\usepackage{algorithmicx}
\usepackage{algorithm}
\usepackage{algpseudocode}
\usepackage{pifont}   
\usepackage{xcolor}   
\usepackage{colortbl} 

\usepackage{amssymb}
\usepackage{kotex}

\definecolor{Gray}{gray}{0.9} 

\usepackage{soul}
\usepackage{hyperref}
\hypersetup{
    colorlinks=true,
    linkcolor=blue,
    filecolor=magenta,
    urlcolor=cyan,
}

\begin{document}

\begin{abstract}

Autonomous robots increasingly rely on vision-language and vision-language-action models for perception and reasoning, but running these models at every control step repeats work whose results are often still valid. This survey examines system-level approaches to reducing this redundancy through three complementary dimensions: scheduling, which determines when expensive inference is invoked; reuse, which retains previously computed results across the perception-to-action pipeline; and execution, which determines how the remaining computations are performed, where they run, and which results the controller must wait for. We classify scheduling methods by their invocation signals, reuse methods by the representations they retain, and execution methods by how they organize computation, overlap inference with action, and distribute work across devices. Across these dimensions, we analyze design assumptions, computational trade-offs, and reported effects on latency and task performance. Our review highlights that reducing computation or action waiting can leave the controller acting on older information, with consequences that depend on task dynamics and when updated actions take effect. Reported efficiency gains also depend on model architecture, hardware, and evaluation metrics, limiting direct comparisons across studies. We outline research directions in freshness-aware scheduling, coordinated reuse, adaptive execution under variable delays, and system-level evaluation of closed-loop responsiveness.
\end{abstract}


\title{System-Level Pipeline Architectures for Eliminating Inference and Data Redundancy in Autonomous Robots}

\author{Kin Chit Chao}
\email{kinchit@umich.edu}
\affiliation{%
  \institution{University of Michigan}
  \city{Ann Arbor}
  \state{MI}
  \country{United States}
}

\author{Shu Jui Chang}
\email{srchang@umich.edu}
\affiliation{%
  \institution{University of Michigan}
  \city{Ann Arbor}
  \state{MI}
  \country{United States}
}

\author{Di Wu}
\email{emmawu@umich.edu}
\affiliation{%
  \institution{University of Michigan}
  \city{Ann Arbor}
  \state{MI}
  \country{United States}
}

\maketitle

\section{Introduction}
\label{sec:intro}


Recent advances in vision-language models (VLMs) and vision-language-action (VLA) models have enabled autonomous robots to integrate visual perception, high-level reasoning, and action generation for complex tasks~\cite{kim2024openvla, chen2025ecotlite}. However, these capabilities introduce substantial computational demands, particularly under the latency and resource constraints of robotic systems. During execution, robots may repeatedly process similar observations, regenerate reasoning that remains relevant, or compute new actions when previous results are still usable. Furthermore, sequential dependencies between reasoning and action generation can delay control even when the underlying computation cannot be eliminated. These challenges raise a central question: how can autonomous robotic systems reduce redundant computation and execution latency while preserving timely and reliable decision-making?

Existing studies have addressed these challenges through selective inference invocation, intermediate-result reuse, and efficient execution architectures. Scheduling approaches reduce unnecessary model calls by separating high-level reasoning from high-frequency control or triggering inference according to changes in the execution context~\cite{zhang2024hirt, lee2026reis}. Reuse methods retain previously computed representations, ranging from visual tokens and model-internal states to reasoning outputs and actions~\cite{duan2026fastecot, qiu2026sdvla}. Execution mechanisms can accelerate reasoning and action generation, overlap inference with ongoing actions, or distribute computation across the robot and remote servers~\cite{duan2026fastecot,song2026pdvlaacceleratingvisionlanguageactionmodel,wang2025specvlaspeculativedecodingvisionlanguageaction,peng2026latencytolerantcloudedgecollaborativevisionlanguageaction}. Although these techniques demonstrate substantial efficiency improvements, their effectiveness often depends on task dynamics, model architecture, and execution conditions~\cite{qiu2026sdvla, lee2026reis}. For example, reuse opportunities may diminish during rapidly changing manipulation tasks~\cite{lee2026reis, wei2026lac}, while parallel decoding and token pruning can exhibit different performance trade-offs depending on the underlying model and evaluation setting~\cite{song2026pdvlaacceleratingvisionlanguageactionmodel, wang2025specvlaspeculativedecodingvisionlanguageaction, tan2025flashvla, qiu2026sdvla}. Consequently, it remains difficult to determine which optimization principles are broadly applicable and how their benefits interact within a complete robotic pipeline.

In this survey, we examine inference and computational redundancy in autonomous robots from a system-level perspective. We organize existing approaches along three complementary dimensions: scheduling, which determines whether and when expensive computation should be invoked; reuse, which identifies previously computed results that can substitute for fresh computation; and execution, which determines how the remaining computations are performed, where they run, and which results the controller must wait for. Rather than evaluating these techniques solely as isolated accelerations, we investigate their underlying assumptions, performance trade-offs, and implications for end-to-end robotic execution. This framework allows us to compare optimization opportunities across different computational stages and identify challenges that arise when multiple techniques interact.

Our analysis reveals several recurring insights. First, reducing redundant computation requires careful management of information validity: infrequent reasoning updates and intermediate-result reuse can improve efficiency but may leave the robot relying on outdated context~\cite{duan2026fastecot, wei2026lac, qiu2026sdvla}. Second, execution mechanisms address different sources of delay. Parallel and speculative decoding can shorten action generation~\cite{song2026pdvlaacceleratingvisionlanguageactionmodel,wang2025specvlaspeculativedecodingvisionlanguageaction}. Asynchronous execution can reduce the time spent waiting for inference~\cite{duan2026fastecot}. Under the lazy asynchronous protocol analyzed in VLALagBench, execution proceeds without inference-induced pauses, and average observation age remains the same as under synchronous execution~\cite{wen2026vlalagbenchunderstandingvlainference}. This distinction matters when assessing how quickly a robot responds to changes in its environment. Third, reported performance gains vary with task characteristics, model architectures, hardware configurations, and evaluation metrics, limiting direct cross-paper comparisons~\cite{lee2026reis, qiu2026sdvla, yang2025efficientvla}. These findings motivate future research toward coordinated scheduling and reuse, adaptive execution under variable delays, and system-level evaluation of how quickly robots execute corrective actions after task-relevant changes. Together, they suggest that efficient robotic inference depends not only on reducing computation, but also on coordinating when information is produced, retained, and consumed.

In summary, this survey makes the following contributions:
\begin{itemize}[leftmargin=*]
    \item A taxonomy that organizes redundancy elimination into scheduling, reuse, and execution, and further classifies scheduling methods by their invocation signal, reuse methods by the representation they retain, and execution mechanisms by the part of the control pipeline they change.
    \item A critical review of each category that relates reported gains to the assumptions and evaluation settings behind them (\Cref{tab:scheduling_comparison,tab:reuse,tab:execution-evidence}).
    \item Cross-cutting findings and open challenges, including freshness-aware triggering, coordinated reuse across pipeline stages, and evaluation protocols based on time to corrective action.
\end{itemize}

The rest of this paper is organized as follows. \Cref{sec:background} motivates the problem of redundant inference in robots. \Cref{sec:taxonomy} introduces our taxonomy, \Cref{sec:review} reviews and analyzes representative methods in each category, \Cref{sec:open_challenges_n_future_directions} discusses open challenges and future directions, and \Cref{sec:conclusion} concludes.

\section{Background}
\label{sec:background}


Computing systems are shifting from reactive tools, which wait for explicit
commands, toward proactive systems that infer context, anticipate needs, and
act before being asked~\cite{lee2026proactive}. For robots, proactivity means
the sense--understand--act loop can no longer wait to be triggered by a user request.
Instead, it must run continuously to interpret rich, open-ended scenes and
decide what to do without explicit instructions. Vision-language-action (VLA)
models~\cite{kim2024openvla} provide this capability by fine-tuning
vision-language models, pretrained on internet-scale image and text data, to
output robot actions directly, allowing robots to act on broad knowledge of
objects and instructions. Reasoning-augmented VLAs such as embodied
chain-of-thought (ECoT)~\cite{zawalski2024ecot} further improve performance by
having the model reason explicitly about the task and scene before acting.
Both, however, come at substantial cost. A model such as OpenVLA requires
roughly 15\,GB of GPU memory in bfloat16 precision and runs at only about
6\,Hz, i.e., six actions per second, even on a desktop
RTX~4090~\cite{kim2024openvla}. This is far beyond embedded platforms such as
the Jetson Orin NX, whose 8--16\,GB of memory is shared between the CPU and
GPU~\cite{lee2026reis}. Adding explicit reasoning makes this worse, as a
single ECoT decision can take around 5\,s compared with under 200\,ms for
OpenVLA without reasoning~\cite{duan2026fastecot}.
 
This latency matters because the physical world does not wait. Robotic
control typically requires inference on the order of
10--100\,ms~\cite{lee2026reis}. When reasoning is slower, observations go
stale before the resulting actions are executed~\cite{lee2026reis}, control
frequency drops, and performance degrades sharply on dynamic
tasks~\cite{zhang2024hirt}. Crucially, much of this computation is redundant.
Consecutive observations differ only slightly, yet conventional pipelines
regenerate nearly identical reasoning at every
timestep~\cite{lee2026reis, duan2026fastecot}. This observation motivates the
central question of our survey: how can robotic systems eliminate redundant
inference while preserving decision quality?

\section{Taxonomy}
\label{sec:taxonomy}


We organize redundancy-elimination techniques into three categories according to the question each one answers. \emph{Scheduling} decides when the expensive model should run. \emph{Reuse} decides which earlier results can stand in for new computation. \emph{Execution} determines how the remaining computations are performed, where they run, and which results the controller must wait for. A single system often combines all three. REIS~\cite{lee2026reis}, for example, gates high-level reasoning on scene change (Scheduling), keeps its cached reasoning context in KV state when no new reasoning is needed (Reuse), and resolves routine decisions with an onboard verification cascade before escalating to full reasoning (Execution). 
 
\subsection{Scheduling: Deciding When to Invoke Expensive Inference}
\label{sec:tax-scheduling}
\paragraph{Definition}
Scheduling determines whether and when expensive inference should be invoked in an autonomous robotic pipeline. This includes both high-level reasoning and action-policy inference.

\paragraph{Motivation}
Although dual-process architectures decouple high-level reasoning from low-level execution~\cite{zhang2024hirt, lee2026reis}, they still face a trade-off between computational redundancy and responsiveness. Frequent inference may waste computational resources when the environment remains stable, while infrequent inference may lead to stale information and delayed responses to critical environmental changes.

\paragraph{Classification criterion}
We categorize scheduling approaches based on the information used to determine when expensive inference is necessary, rather than the underlying model architecture. This distinction allows us to compare scheduling strategies in terms of their computational overhead, triggering reliability, and responsiveness to environmental changes.

\paragraph{Scheduling strategies by invocation information}
We categorize scheduling strategies according to the information used to determine when expensive inference should be invoked:

 \begin{enumerate}[leftmargin=*]
     \item \textbf{Time-driven.} Inference is invoked at predefined intervals, independently of environmental changes~\cite{zhang2024hirt, chen2025fisvla}.
     \item \textbf{Observation-driven.} Environmental changes, typically extracted from visual representations, determine whether inference is necessary~\cite{lee2026reis, wu2026react}.
     \item \textbf{Action- and task-driven.} Scheduling decisions depend on action history, motion dynamics, or the current task phase~\cite{agrawal2026skipvla, li2026spvla}.
     \item \textbf{Uncertainty-driven.} Estimated uncertainty or inconsistency in predicted outcomes indicates when additional inference may be necessary~\cite{yang2026tud}.
 \end{enumerate}

\noindent Some methods do not rely on a single signal. Learned orchestration policies combine task state, execution history, and the remaining resource budget~\cite{liu2026rarrl}. We therefore classify them by their decision mechanism, described next, and review them separately in \Cref{sec:rev-sched-learned}.

 \paragraph{Decision mechanism} Scheduling methods also differ in how they translate available information into invocation decisions. Predefined rules use fixed update intervals or heuristic thresholds to determine when inference should run~\cite{zhang2024hirt, li2026spvla, yang2026tud}. Other methods employ learned estimators to identify task-relevant changes, often combining the estimated signals with threshold-based triggering rules~\cite{wu2026react}. More adaptive approaches use learned orchestration policies, such as reinforcement learning (RL), to select whether to invoke reasoning and how much computation to allocate based on the current execution state and resource budget~\cite{liu2026rarrl}. These mechanisms are not mutually exclusive, as learned estimators may operate alongside predefined triggering rules.

 \paragraph{Invocation target} Scheduling methods further differ in what computation they control. Some schedule high-level reasoning or updates to representations used by a fast execution policy~\cite{yang2026tud, liu2026rarrl}, while others control full action-policy inference~\cite{li2026spvla}. In some systems, the scheduler selects between a VLA policy and a classical motion planner rather than simply skipping inference~\cite{agrawal2026skipvla}. Distinguishing these targets is important because they incur different computational costs and affect different levels of robotic decision-making.

 Together, these dimensions distinguish what information triggers inference, how the decision is made, and which computation is affected. They provide a framework for comparing existing scheduling methods in \Cref{sec:rev-scheduling}.
\subsection{Reuse: Substituting Earlier Results for Fresh Computation}
\label{sec:tax-reuse}
 
\paragraph{Definition}
Reuse covers any mechanism that carries an intermediate result forward from earlier computation and uses it in place of a fresh result. The premise follows
from \Cref{sec:background}. A robot's surroundings change very little between consecutive observations, so many intermediate results remain valid for several
control steps. Fast ECoT measures this on the Bridge V2 dataset, where the plan the model writes changes by only 8.4\% between consecutive timesteps on
average~\cite{duan2026fastecot}. REIS reaches the same conclusion from another direction. Skipping frames whose visual features barely change yields about a 14$\times$ speedup on its own~\cite{lee2026reis}.
 
\paragraph{What gets reused, from input to output}
A VLA processes each observation in stages. A vision encoder first splits the camera image into \emph{tokens}, small image patches represented as vectors. A language-model backbone then processes these tokens together with the instruction. Inside every transformer layer, the backbone computes a \emph{key} and a \emph{value} vector for each token, and the stored collection of these vectors is called the \emph{key-value (KV) cache}. Reasoning-augmented models then write out reasoning text, and an action decoder finally produces the motor command. We order reuse techniques along this pipeline, from the earliest stage to the last.
 
\begin{enumerate}[leftmargin=*]
  \item \textbf{Input tokens.} Visual tokens from earlier frames stand in for tokens of the current frame~\cite{liu2025ttfvla}.
  \item \textbf{Latent features.} Compact feature vectors produced by a large model are reused by a smaller downstream module across several steps~\cite{zhang2024hirt, li2025cronusvla, yang2025efficientvla}.
  \item \textbf{Model-internal state.} KV-cache entries of tokens that did not change are reused instead of recomputed~\cite{xu2025vlacache, wei2026lac, qiu2026sdvla, lee2026reis}.
  \item \textbf{Reasoning text.} Segments of chain-of-thought reasoning are cached and carried into later steps~\cite{duan2026fastecot}.
  \item \textbf{Actions.} A previous action or action chunk is executed again, or serves as the starting point for generating the next one~\cite{zhao2023act, black2025rtc, tan2025flashvla, oi2026actioncache}.
\end{enumerate}
 
We argue that this ordering is more than a convenient list. Moving up from input
toward output, each successful reuse skips more computation. Reusing a token skips
only part of the vision encoder's work, while reusing an action skips the
entire forward pass. Moving up also raises the cost of reusing something
stale. A stale token is one input among hundreds, and the rest of the model can
still compensate for it. A stale action, in contrast, acts directly on the
physical world. The ladder is therefore also a tradeoff axis between savings
and risk, which gives \Cref{sec:rev-reuse} a concrete question to test.
 
\paragraph{Two other ways reuse methods differ}
Methods that reuse the same kind of result can still differ in two ways, in
how far the stored result travels and in how they decide it is out of date.
 
\emph{Reuse scope} describes how far a stored result travels. Most methods reuse results across consecutive control steps. EfficientVLA instead reuses features across the denoising steps of a single decision~\cite{yang2025efficientvla}. Diffusion and flow-matching action decoders generate an action by starting from random noise and refining it over several such denoising steps, so this form of reuse exploits redundancy inside one decision rather than redundancy over time. At the other extreme, ActionCache and AMS retrieve stored results from earlier episodes, or even from different tasks, by searching for similar past situations~\cite{oi2026actioncache, zheng2025ams}.
 
\emph{Invalidation policy} describes how a system decides that a stored result has gone stale and must be recomputed. Rule-based policies compare a hand-designed signal, such as pixel change or attention scores (how strongly the model attends to each token), against a threshold. Learned policies train a small network to make the decision, as LAC and SD-VLA do~\cite{wei2026lac, qiu2026sdvla}. Invalidating a cache is effectively a decision to run the expensive model again, so this axis is where Reuse connects most directly to Scheduling.
 
\subsection{Execution: Reducing the Cost of Computation That Must Still Run}
\label{sec:tax-execution}
\paragraph{Definition}
We define execution as the organization of inference and action generation within the robot control loop. It determines how and where the required computations run, which results the controller must wait for, and when updated results take effect in control. Scheduling determines when an update is requested, while reuse determines which prior results are carried forward for later use. We classify mechanisms individually because a single system can combine mechanisms from multiple dimensions.

\paragraph{Motivation} 
Even when a system skips redundant updates or reuses prior results, it still needs to make the remaining computations available in time to affect control. VLALagBench illustrates why continuity of motion and freshness of observations are distinct. Under the conditions it analyzes, lazy asynchronous execution avoids inference-induced pauses while retaining the same average observation age as synchronous execution~\cite{wen2026vlalagbenchunderstandingvlainference}. We therefore distinguish inference latency from observation age at action execution. We also consider the time from a task-relevant change to the execution of a corrective action, which can depend on when an update is triggered, which prior results remain in use, and when the new action takes effect.

\paragraph{Classification}
We classify execution mechanisms by the part of the control pipeline they change. 

The first group changes how reasoning steps and action outputs are computed. Fast ECoT uses reasoning from the previous timestep to let several reasoning branches run concurrently and uses continuous batching to serve those branches~\cite{duan2026fastecot}. Other methods target the generation of action outputs. Spec-VLA drafts action tokens and verifies them in parallel with a relaxed acceptance rule~\cite{wang2025specvlaspeculativedecodingvisionlanguageaction}. PD-VLA uses parallel decoding to generate the actions in a chunk~\cite{song2026pdvlaacceleratingvisionlanguageactionmodel}.

The second group changes whether the controller can continue issuing actions while inference is in progress and how a newly computed action takes effect. HiRT combines current visual observations with the latest available features from a slower vision-language model~\cite{zhang2024hirt}. Fast ECoT separates reasoning updates from action generation so that the action path can proceed while a reasoning update is pending~\cite{duan2026fastecot}. For policies that produce action chunks, overlapping inference with execution also raises a handoff problem. RTC generates the next chunk while the current chunk is being executed and conditions the new chunk on actions already committed to execution~\cite{black2025rtc}.

The third group concerns where computation runs and how results cross device boundaries. REIS evaluates its planning and execution pipeline on a Jetson Orin NX. Its local verification cascade can preserve the current high-level decision, while a revised decision depends on the full reasoning path when verification cannot retain the current one~\cite{lee2026reis}. In CloudEdgeVLA, the edge policy combines current local visual features with the most recently received cloud planning features, allowing local action generation to continue while a newer cloud update is pending~\cite{peng2026latencytolerantcloudedgecollaborativevisionlanguageaction}. ActECC runs the model backbone in the cloud and generates actions
at the edge. It overlaps the resulting cloud--edge update with
execution of the current action chunk, using the chunk's estimated
remaining usable duration and the predicted update time to schedule
replanning~\cite{zheng2026acteccactionchunktemporal}.

\section{Review and Analysis}
\label{sec:review}


\subsection{Inference Scheduling by Invocation Signal}
\label{sec:rev-scheduling}

This subsection reviews when to invoke computation, following the categories in \Cref{sec:tax-scheduling}. For each category of invocation signal, we examine three research questions and summarize the answers in \Cref{sec:rev-sched-findings}.

\begin{itemize}[leftmargin=*]
    \item \textbf{RQ-S1 --- Decision.} How does the system determine whether inference is necessary?
    \item \textbf{RQ-S2 --- Continuity.} How does the system maintain timely and consistent behavior when inference is skipped or delayed?
    \item \textbf{RQ-S3 --- Evaluation.} How much computation is actually saved, and at what performance cost?
\end{itemize}

\noindent \Cref{tab:scheduling_comparison} summarizes the reviewed methods.

\subsubsection{Time-driven Scheduling}
\label{sec:rev-sched-time}
HiRT adopts a fixed multi-rate architecture that enables high-frequency action execution while running expensive VLM inference at a lower frequency~\cite{zhang2024hirt}. By decoupling high-level inference from fast policy execution, HiRT reports a 58\% reduction in inference time delay and improves success rates from 48\% to 75\% on dynamic manipulation tasks~\cite{zhang2024hirt}.

FiS-VLA follows a similar dual-system design but integrates the fast execution module into a unified VLA model through partial parameter sharing~\cite{chen2025fisvla}. Its fast policy processes high-frequency sensory inputs while receiving periodically updated high-level representations from the slow system. FiS-VLA achieves a control frequency of 117.7\,Hz with an action chunk size of eight, while improving average success rates by 8\% in simulation and 11\% in real-world tasks over the reported baselines~\cite{chen2025fisvla}.

Both approaches decouple fast execution from slow inference, but neither guarantees that high-level information is refreshed when task-critical changes occur. Although the fast policies can react to new sensory inputs, they may still rely on outdated high-level representations between updates. Furthermore, fixed refresh intervals may cause unnecessary inference when the environment remains stable while delaying high-level updates in rapidly changing situations. These limitations motivate adaptive scheduling mechanisms that trigger expensive inference according to the current execution context rather than elapsed time alone.

\subsubsection{Observation-driven Scheduling}
\label{sec:rev-sched-obs}
Observation-driven scheduling invokes expensive inference based on changes in the environment rather than fixed update intervals. REIS employs EMA-HSVS scene-change gating and KV-steered affordance routing to determine when high-level reasoning is necessary~\cite{lee2026reis}. In contrast, React When You Need To uses a learned event estimator to predict action-relevant changes from visual representations~\cite{wu2026react}. While both approaches rely on observations, REIS emphasizes scene-change detection and lightweight subgoal verification, whereas React learns to estimate whether environmental changes may affect the current action policy.

When inference is skipped, REIS reuses existing high-level reasoning context, while React continues executing a previously generated action chunk. Upon detecting a relevant event, React triggers early VLA inference and blends overlapping action chunks to maintain motion continuity. REIS reports a 15.58$\times$ execution speedup on ALFRED, a benchmark of household instruction following dominated by high-level planning, with episode accuracy decreasing from 55.4\% to 51.2\%~\cite{lee2026reis}. React achieves 95\% average full-task success across three real-world settings, outperforming its strongest baseline by 55 percentage points~\cite{wu2026react}.

However, observation-driven methods still face challenges in identifying task-critical changes. REIS disables scene gating during manipulation to preserve sensitivity to local object changes, illustrating the limitations of scene-level similarity~\cite{lee2026reis}. Although React explicitly estimates action relevance, its reliability may depend on how well the learned estimator generalizes to unseen events. More broadly, visual change does not necessarily indicate that an existing decision has become invalid, while subtle changes may still require immediate inference.

\subsubsection{Action- and Task-driven Scheduling}
\label{sec:rev-sched-action}
Action- and task-driven scheduling exploits execution information to determine when expensive VLA inference can be replaced by lightweight alternatives. SP-VLA uses action-aware heuristics, including recent action dynamics and velocity thresholds, to switch between full VLA inference for deliberative actions and a lightweight ridge-regression generator for intuitive actions~\cite{li2026spvla}. In contrast, SkipVLA exploits the structure of manipulation tasks by assigning free-space motion to a classical planner while reserving VLA inference for contact-rich operations such as grasping and placing~\cite{agrawal2026skipvla}.

During lightweight execution, SP-VLA extrapolates actions from recent action history, whereas SkipVLA uses a target-prediction module built on frozen vision-language features to provide goal poses for motion planning. SP-VLA reports 1.5$\times$ acceleration on LIBERO and 2.4$\times$ on SimplerEnv, although these results reflect its combined model scheduling and token pruning framework~\cite{li2026spvla}. SkipVLA achieves up to 2.5$\times$ faster task completion while reducing VLA queries and computational energy consumption in its evaluated manipulation tasks~\cite{agrawal2026skipvla}.

However, both approaches depend on assumptions about execution structure. SP-VLA assumes that recent action dynamics can indicate when lightweight action prediction is sufficient, but predictable motion may not reflect unexpected environmental changes requiring renewed VLA inference. SkipVLA assumes that free-space and contact-rich phases can be separated, potentially limiting its applicability to continuous-contact manipulation tasks. More broadly, exploiting execution structure can reduce redundant inference, but the reliability of this strategy depends on whether the assumed structure remains valid during execution.

\subsubsection{Uncertainty-driven Scheduling}
\label{sec:rev-sched-unc}
TUD uses predictive action-plan dispersion to determine when expensive generalist reasoning should be refreshed. Instead of relying on visual similarity or predefined task phases, TUD compares the specialist's repeated predictions for the same upcoming action slot under cached generalist context. The dispersion among these predictions serves as a lightweight uncertainty signal, requiring no auxiliary uncertainty model~\cite{yang2026tud}.

During execution, the specialist continues generating actions using cached generalist context while the scheduler monitors predictive dispersion. When the running mean of dispersion exceeds an adaptive threshold, the generalist is invoked to refresh the context. A maximum refresh interval provides an additional safeguard against prolonged reuse. In real-world SO-101 experiments, TUD reports an 83.3\% task success rate compared with 46.7\% for the strongest fixed-interval baseline, while reducing generalist calls by approximately 75\%~\cite{yang2026tud}.

However, prediction consistency does not necessarily imply prediction correctness. If the specialist repeatedly generates similar but incorrect predictions, dispersion may remain low even when renewed reasoning is necessary. Although the maximum refresh interval limits how long generalist invocation can be deferred, it cannot guarantee immediate detection of task-critical changes. This illustrates a fundamental limitation of uncertainty-driven scheduling: low predictive disagreement is not sufficient evidence that the current plan remains valid.

\subsubsection{Learned Orchestration}
\label{sec:rev-sched-learned}
Beyond predefined scheduling rules and heuristic thresholds, RARRL adopts reinforcement learning to optimize high-level reasoning orchestration. Its policy considers task state, execution history, and remaining computational resources to decide whether reasoning is needed, which reasoning role to invoke, and how much computation to allocate~\cite{liu2026rarrl}. Unlike hand-designed heuristics, this approach explicitly optimizes the trade-off between task success and reasoning cost. In abstract structured-navigation experiments, RARRL reports an 84.6\% task success rate with 6.9 reasoning invocations per episode, compared with 75.4\% and 13.5 invocations for a heuristic baseline~\cite{liu2026rarrl}.

However, these results come from an abstract navigation environment rather than physical manipulation. Because the policy learns when reasoning pays off from its training distribution and reward design, it remains unclear how well the learned invocation behavior transfers to unseen tasks, real sensors, or different hardware budgets.

\subsubsection{What we learn across scheduling signals}
\label{sec:rev-sched-findings}
Looking across the reviewed methods, four patterns stand out. Each answers part of our research questions and leads to a challenge in \Cref{sec:ch-scheduling}.

\paragraph{Finding S1. Every invocation signal is a proxy with a blind spot}
No reviewed method directly measures whether the current decision has become invalid. Each instead observes a proxy. Fixed intervals ignore events entirely (\Cref{sec:rev-sched-time}). Visual change can fire on irrelevant motion and miss small but critical changes, which is why REIS disables its scene gate during manipulation (\Cref{sec:rev-sched-obs})~\cite{lee2026reis}. Action dynamics and task phases assume that the task follows its expected structure (\Cref{sec:rev-sched-action}). Predictive dispersion measures consistency rather than correctness (\Cref{sec:rev-sched-unc}). Consequently, adaptive methods keep a fallback rule. TUD bounds deferral with a maximum refresh interval~\cite{yang2026tud}, and React pairs its learned estimator with a triggering threshold~\cite{wu2026react}. This answers RQ-S1. Systems decide through proxy signals, and the reliability of a scheduler is bounded by the blind spot of the signal it uses.

\paragraph{Finding S2. What runs in place of inference determines what the robot can still react to}
When inference is skipped, the reviewed methods fall back on very different substitutes. HiRT, FiS-VLA, and TUD keep a fast policy that still reads current observations but conditions on cached high-level context~\cite{zhang2024hirt, chen2025fisvla, yang2026tud}. React continues an existing action chunk~\cite{wu2026react}, SP-VLA extrapolates from recent actions~\cite{li2026spvla}, and SkipVLA hands control to a classical planner~\cite{agrawal2026skipvla}. A substitute that reads current observations can respond to low-level changes, such as a small shift in object position, but not to changes that require a new high-level decision. A substitute that replays or extrapolates past outputs cannot respond to either until the scheduler fires. This answers RQ-S2. Timely behavior during skipped inference depends as much on the substitute as on the trigger, yet papers rarely evaluate the two separately.

\paragraph{Finding S3. Adaptive scheduling often improves success, but savings are reported in incompatible units}
Most reviewed methods report higher success than their baselines. TUD raises real-world success from 46.7\% to 83.3\% while making about 75\% fewer generalist calls~\cite{yang2026tud}, and RARRL raises success from 75.4\% to 84.6\% with roughly half the reasoning invocations~\cite{liu2026rarrl}. Because these baselines invoke inference on a fixed schedule, the gains suggest that invoking inference at the right moment matters as much as invoking it less often. REIS is the main exception, trading a 4.2-point drop in episode accuracy for its speedup~\cite{lee2026reis}. However, the reported savings use different units: inference delay (HiRT), control frequency (FiS-VLA), end-to-end speedup (REIS, SP-VLA, SkipVLA), and number of model calls (TUD, RARRL). Some figures also include optimizations other than scheduling, such as SP-VLA's token pruning~\cite{li2026spvla}. This answers RQ-S3 only partially. Scheduling rarely costs task success in the reported settings, but how much computation it saves cannot be compared across papers.

\paragraph{Finding S4. The cost of the trigger itself is rarely isolated}
Signals differ widely in their own cost. A fixed timer is essentially free, whereas a learned event estimator~\cite{wu2026react} or an RL orchestration policy~\cite{liu2026rarrl} adds a model that must run at every control step. Among the reviewed papers, this overhead is usually folded into end-to-end results rather than reported separately, so it is unclear how much of each method's savings the trigger consumes, particularly on embedded hardware.

\noindent Because these studies differ in invocation targets, benchmarks, hardware platforms, and metrics, the figures in \Cref{tab:scheduling_comparison} should be interpreted within their own evaluation settings rather than as direct comparisons of scheduling effectiveness.

\begin{table*}[t]
\centering
\caption{Comparison of inference scheduling approaches in autonomous robotic systems. The mechanism is given in parentheses: rule-based (R), learned estimator (LE), or learned policy (LP). Reported results are obtained under different evaluation settings and are not directly comparable (\Cref{sec:rev-sched-findings}, Finding~S3). A dash means that no comparable figure is summarized in our review.}
\label{tab:scheduling_comparison}

\small
\renewcommand{\arraystretch}{1.2}
\begin{tabularx}{\textwidth}{
    @{}
    >{\raggedright\arraybackslash}p{1.35cm}
    >{\raggedright\arraybackslash}X
    >{\raggedright\arraybackslash}X
    >{\raggedright\arraybackslash}X
    >{\raggedright\arraybackslash}X
    >{\raggedright\arraybackslash}X
    @{}
}
\toprule
\textbf{Work} &
\textbf{Signal (Mechanism)} &
\textbf{Computation Controlled} &
\textbf{Efficiency Gain} &
\textbf{Task Performance} &
\textbf{Key Assumption / Potential Limitation} \\
\midrule

HiRT~\cite{zhang2024hirt} &
Fixed multi-rate updates (R) &
Slow VLM inference &
58\% lower inference time delay &
48\%\,$\rightarrow$\,75\% success (dynamic task) &
Fixed refresh intervals may leave stale high-level context. \\

FiS-VLA~\cite{chen2025fisvla} &
Fixed fast/slow frequency ratio (R) &
Slow-system representation refresh &
117.7\,Hz control frequency (chunk size 8) &
+8\% (sim.), +11\% (real) avg.\ success &
High-level information may become stale between updates. \\

REIS~\cite{lee2026reis} &
Visual-change gating and affordance routing (R) &
High-level reasoning &
15.58$\times$ execution speedup (ALFRED) &
55.4\%\,$\rightarrow$\,51.2\% episode accuracy &
Visual similarity may not capture subtle task-critical changes. \\

React~\cite{wu2026react} &
Action-relevant event estimation (LE) &
Early VLA inference on action chunks &
-- &
95\% avg.\ full-task success (+55\,pt over strongest baseline) &
Event detection may not generalize to unseen task-critical changes. \\

SP-VLA~\cite{li2026spvla} &
Action history and velocity thresholds (R) &
Full VLA action inference &
1.5$\times$ (LIBERO), 2.4$\times$ (SimplerEnv); incl.\ token pruning &
-- &
Recent action dynamics may not reflect unexpected decision needs. \\

SkipVLA~\cite{agrawal2026skipvla} &
Task phase, target proximity, and gripper events (R) &
VLA inference replaced by classical planning &
Up to 2.5$\times$ faster task completion &
-- &
Relies on separable free-space and contact-rich phases. \\

TUD~\cite{yang2026tud} &
Predictive action dispersion (R, adaptive threshold) &
Generalist reasoning &
$\approx$75\% fewer generalist calls &
46.7\%\,$\rightarrow$\,83.3\% success (SO-101) &
Consistent action predictions do not guarantee correctness. \\

RARRL~\cite{liu2026rarrl} &
Resource-aware orchestration (LP) &
Reasoning invocation and computation budget &
13.5\,$\rightarrow$\,6.9 invocations per episode &
75.4\%\,$\rightarrow$\,84.6\% success (abstract navigation) &
Policy performance depends on training and reward assumptions. \\

\bottomrule
\end{tabularx}

\end{table*}

\subsection{Reuse Along the Perception-to-Action Pipeline}
\label{sec:rev-reuse}

This subsection reviews reuse methods level by level, following
\Cref{sec:tax-reuse}, and then draws findings that cut across levels. We ask
three research questions.
 
\begin{itemize}[leftmargin=*]
  \item \textbf{RQ-R1.} Which intermediate results stay valid across time, and
  how much computation does reusing them save?
  \item \textbf{RQ-R2.} How do systems detect that a stored result has gone
  stale?
  \item \textbf{RQ-R3.} What does reuse cost in task success?
\end{itemize}
 
\noindent \Cref{tab:reuse} summarizes the reviewed methods.

\subsubsection{Level 1, input tokens}
Token-level reuse substitutes visual tokens from earlier frames for tokens of
the current frame. Before such reuse can cut latency, it must first be shown
not to hurt the robot's decisions, since a reused token describes the past
rather than the present. TTF-VLA tests exactly this
question~\cite{liu2025ttfvla}. For image patches that barely change between
frames, it keeps the previous frame's token instead of computing a new one.
This creates a risk. If an object moves slowly, each frame's change may be too
small to notice, so the old token keeps being reused even as the real scene
drifts further away from it. To prevent this, TTF-VLA periodically discards
every stored token and computes all of them fresh from the current image, once
every three frames in its experiments, which stops errors from building up.
With this safeguard, reuse does not hurt decisions and in fact helps them,
raising average success on LIBERO from 68.4\% to 72.4\%. The authors attribute
the gain to filtering out visual noise such as lighting flicker and motion
blur.

Whether this also saves time depends on how the reused tokens are handled.
TTF-VLA's own implementation still passes every token through the full model,
so it gains no speed and adds under 2\% to runtime for comparing patches. 
However, when a different research group, the authors of DySta (a KV-cache
method we review in Level 3), applied TTF-VLA to two
other base models, they measured it as 1.29$\times$ faster~\cite{qiu2026sdvla}. Together, these results suggest
that token reuse can be both safe and fast, but no robotics paper we reviewed
designs token reuse primarily to reduce latency. Most work at the token level
instead prunes tokens, meaning it deletes the ones it judges unimportant rather
than replacing them with stored copies. Pruning removes computation instead of
substituting earlier results, so it falls outside our reuse levels; we note it
only where it is combined with reuse, as in SP-VLA, EfficientVLA, and
FlashVLA~\cite{li2026spvla, yang2025efficientvla, tan2025flashvla}. A further weakness is that pixel similarity is an unreliable signal
for reuse. The same DySta authors show that image regions that are
visually static can still drift substantially in the model's internal
representation~\cite{qiu2026sdvla}.
 
\subsubsection{Level 2, latent features}
HiRT pairs a large VLM with a small, fast policy~\cite{zhang2024hirt}. The VLM
runs at a low rate and stores its latest output features in a cache. Between
updates, the fast policy reads the most recent cached features to choose
actions. Because these features may be several steps old, HiRT trains the
policy on features computed from randomly chosen past frames, which makes it
tolerant of stale inputs. This doubles control frequency on static tasks with
comparable success and raises success on a dynamic real-world task from 48\% to
75\%. CronusVLA caches motion features from past frames in a first-in, first-out
queue so that its multi-frame model does not re-encode the whole history at
every step~\cite{li2025cronusvla}. It runs at 8.73\,Hz, compared with
3.09\,Hz for a multi-frame OpenVLA baseline, although part of this gain comes
from also removing token-by-token action decoding.
EfficientVLA reuses intermediate outputs inside the diffusion action decoder of
CogACT, recomputing them only every few denoising
steps~\cite{yang2025efficientvla}. Combined with layer and token pruning, this
yields a 1.93$\times$ speedup with a 0.6 percentage-point drop in success. Its
cache interval is fixed, and the authors name adaptive caching as future work.
 
\subsubsection{Level 3, model-internal state}
Reusing the KV cache is the most widely studied form of reuse, with more methods than any other level. If a token barely changes between
frames, its keys and values barely change either, so the stored vectors can be
reused. VLA-Cache identifies such tokens, always recomputes tokens that matter
to the task, and adjusts how much it reuses in each layer~\cite{xu2025vlacache}.
It reports up to a 1.7$\times$ reduction in GPU latency with negligible loss in
success. Deciding which tokens to reuse with a fixed, hand-written rule has a cost, however. LAC shows a rule-based
selector caching a target basket simply because the basket had not yet moved,
which deprives the policy of updates exactly when the robot reaches
it~\cite{wei2026lac}. LAC replaces the rule with a small learned network driven
by optical flow, a per-pixel estimate of motion between frames, together with a
second network that sets how many tokens to cache. This lets it cache about
40\% of tokens instead of 20\%, reaching a 1.76$\times$ wall-clock speedup while
raising average LIBERO success from 75.0\% to 76.9\%. LAC also refreshes a
small random fraction of cached tokens at each step to stop errors from
accumulating.
 
DySta goes further and trains the model to split visual tokens into static and
dynamic groups~\cite{qiu2026sdvla}. Its backbone uses causal attention, in which
each token sees only the tokens placed before it. Placing static tokens first
therefore keeps their KV entries unaffected by changes in the dynamic tokens. A
learned gate decides when to refresh the static cache. DySta reports a
2.26$\times$ speedup on SimplerEnv and 1.70$\times$ on LIBERO, and replacing the
learned gate with refreshes at fixed intervals lowers success on every task in
its ablation. REIS uses KV state differently~\cite{lee2026reis}. It computes
steering vectors offline and injects them into cached KV states, so a
lightweight router can decide whether to keep the current action, switch to a
new movement, or escalate to full reasoning, all without generating text.
 
\subsubsection{Level 4, reasoning text}
Fast ECoT is the main representative of this level~\cite{duan2026fastecot}.
Embodied chain-of-thought writes the same fields at every step (task, plan,
subtask, movement, and visible objects), and the high-level fields rarely
change. Fast ECoT caches them and regenerates the remaining fields in parallel,
using the cached text as context. On LIBERO this cuts latency per step from
about 5.0\,s to 2.2\,s, or to 0.69\,s with asynchronous updates, while average
success rises from 73.3\% to 80.0\%. Its ablation also shows where reuse breaks
down. In an ablation on LIBERO-Object, updating high-level reasoning only every
five steps raises success slightly, from 77\% to 79\%, and full Fast ECoT,
which conditions every field on cached reasoning, reaches 83\%. Updating every field only every five steps lowers
it to 70\%, and never updating reasoning lowers it to 35\%, with robots stalling
after a grasp instead of moving on. Beyond Fast ECoT, few papers reuse reasoning, and Fast ECoT depends on a fixed reasoning
template.
 
\subsubsection{Level 5, actions}
Reusing an action saves more computation than reusing anything else, because
an action is the final output of the model. When a robot repeats or builds on
a stored action, it can skip running the entire model for that step. 

Action chunking, introduced in
ACT, predicts a short sequence of future actions in one inference and executes
several of them before querying the model again~\cite{zhao2023act}. It can be
read as reusing one inference across many control steps. Real-Time Chunking
(RTC) addresses the jerky motion that chunking produces when one chunk ends and
the next begins~\cite{black2025rtc}. It generates the next chunk while the
current one executes, holds fixed the actions that will run anyway, and fills
in the remainder to match them, a process called inpainting. RTC stays robust
with 200\,ms of injected delay, while baselines that average overlapping chunks
oscillate badly enough to trigger the robot's protective stop.
 
FlashVLA reuses the previous action when both recent actions and visual tokens
are stable~\cite{tan2025flashvla}. Combined with visual token pruning, this
reduces FLOPs, the count of arithmetic operations, by 55.7\% and latency by
36.0\% on LIBERO with a 0.7 percentage-point drop in success. ActionCache extends action reuse beyond a
single episode~\cite{oi2026actioncache}. It stores partially denoised action
chunks from successful episodes, retrieves the closest match by comparing
compact features from the VLM, and starts generation from that match so that
few or no denoising steps are needed. On VLABench, this speeds the action
decoder of $\pi_{0.5}$ by up to 10.44$\times$ while keeping success at the
level of the full model (40.9\% versus 38.8\%), even when no denoising runs
at all. REIS's router also includes a ``keep current action''
outcome, which skips reasoning entirely for routine steps~\cite{lee2026reis}.
 
\subsubsection{Systems that reuse across levels}
AMS treats reuse as an operating-system service~\cite{zheng2025ams}. It keeps a
context pool holding vision-encoder KV caches, language-model KV caches, and
diffusion states, and it looks up reusable entries by comparing the current
instruction and image with stored ones. Frequently used entries stay in GPU
memory and rarely used ones move to CPU memory, much like a memory hierarchy.
AMS reports that a single action step of $\pi_0$ produces about 63\,MB of vision
KV cache, 165\,MB of language KV cache, and 165\,MB of diffusion state. On
repetitive real-robot tasks, it shortens execution by 29--74\% on a second run
and raises success by 7--24$\times$. Most of this gain comes from replaying
successful earlier context, which reduces the number of steps, rather than from
faster individual steps.
 
\subsubsection{What we learn across levels}
\label{sec:rev-findings}
 
Looking across all five levels, six patterns stand out. Each one answers part
of our research questions and leads to a challenge in \Cref{sec:ch-reuse}.
 
\paragraph{Finding R1. Unchecked reuse degrades performance}
If a method keeps reusing old results without checking them, performance falls.
When Fast ECoT never refreshes its cached reasoning, success drops to 35\% and
the robot stalls after grasping an object~\cite{duan2026fastecot}. When a fixed
rule keeps reusing a target only because it has not moved, LAC's baseline fails
at the moment the robot reaches it~\cite{wei2026lac}. When DySta refreshes its
cache on a fixed schedule instead of when needed, success drops on every task
it tests~\cite{qiu2026sdvla}.
 
For this reason, every strong method includes a way to force fresh computation.
VLA-Cache always recomputes the tokens most important to the
task~\cite{xu2025vlacache}. LAC refreshes a small random share of its cache at
every step~\cite{wei2026lac}. ActionCache runs the full model whenever no stored
result is similar enough~\cite{oi2026actioncache}. This answers RQ-R2. Detecting
stale results is essential, but every paper invents its own way of doing it.
 
\paragraph{Finding R2. Reuse can improve task success}
Several methods report higher success after adding reuse. TTF-VLA, which reuses
past tokens specifically to improve decisions, gains 4.0 points on
LIBERO~\cite{liu2025ttfvla}. Fast ECoT raises success from 77\% to 83\% in its
ablation~\cite{duan2026fastecot}, LAC gains 1.9 points on
LIBERO~\cite{wei2026lac}, and DySta gains 4.9 points on
SimplerEnv~\cite{qiu2026sdvla}.
 
The papers explain this in different ways. TTF-VLA says reuse filters out
visual noise, Fast ECoT says it smooths decisions over time, and LAC says it
helps the model ignore distractions. No paper tests its explanation directly.
For RQ-R3, this means reuse does not always cost success, and sometimes it
helps.
 
\paragraph{Finding R3. Gains depend on how quickly the scene changes}
REIS is 27.35$\times$ faster in navigation, where the view changes gradually,
but only 2.34$\times$ faster in manipulation, where it turns off its scene
check so that it can notice small changes to objects~\cite{lee2026reis}. LAC
also reports smaller gains when the whole view changes quickly, for example
when the camera moves fast~\cite{wei2026lac}. In short, reuse saves the most
during calm stretches of a task and the least during the precise moments that
matter most.
 
\paragraph{Finding R4. Reported speedups are difficult to compare}
The same method can look very different depending on who tests it. FlashVLA
reports a 0.7-point drop in success in its own experiments~\cite{tan2025flashvla},
but when the DySta authors apply it to a different base model, OpenVLA-OFT,
average success on LIBERO falls from 95.4\% to 80.0\%~\cite{qiu2026sdvla}.
VLA-Cache reports up to 1.7$\times$ faster inference~\cite{xu2025vlacache},
while EfficientVLA measures only 1.38$\times$ for it on CogACT, because that
model's language backbone is slowed mainly by memory access rather than by
computation~\cite{yang2025efficientvla}. Papers also measure speed in
different ways. Some report GPU latency or FLOPs, REIS reports how fast the
robot moves~\cite{lee2026reis}, and ActionCache times only the action
decoder~\cite{oi2026actioncache}. Because of this, RQ-R1 cannot yet be answered
by a single comparison across papers.
 
\paragraph{Finding R5. Research is unevenly distributed across levels}
Most methods reuse the KV cache (Level 3). Only a few reuse input tokens
(Level 1) or reasoning text (Level 4), and the reasoning-level methods all
depend on one fixed reasoning format.
 
\paragraph{Finding R6. Levels are studied in isolation, and cache memory is rarely reported}
AMS is the only reviewed system that reuses results at several levels at
once~\cite{zheng2025ams}. The others each pick a single level. In addition,
most papers report speed and success but not how much memory their stored
results take up. AMS and ActionCache are exceptions, and AMS's figure of
hundreds of megabytes per step shows that this cost is not small.
 
\begin{table*}[t]
\centering
\caption{Reviewed reuse methods. ``Scope'' is how far a stored result travels.
``Invalidation'' is how the method decides to recompute. Speedups are reported
by each paper in its own setting and are not directly comparable
(\Cref{sec:rev-findings}, Finding~R4). A dash means that no comparable figure
is reported.}
\label{tab:reuse}
\footnotesize
\begin{tabularx}{\textwidth}{@{}l c l >{\raggedright\arraybackslash}p{2.9cm} c >{\raggedright\arraybackslash}X >{\raggedright\arraybackslash}X@{}}
\toprule
\textbf{Method} & \textbf{Level} & \textbf{Scope} & \textbf{Invalidation} &
\textbf{Train-free} & \textbf{Reported speedup (what is measured)} &
\textbf{Reported success change} \\
\midrule
TTF-VLA~\cite{liu2025ttfvla} & 1 & Control steps & Rule (pixel, attention), keyframes & Yes & Under 2\% slower in own tests, 1.29$\times$ faster in DySta's tests & 68.4\% to 72.4\% (LIBERO) \\
HiRT~\cite{zhang2024hirt} & 2 & Control steps & Fixed low rate & No & About 2$\times$ control frequency (static tasks) & 48\% to 75\% (dynamic task) \\
CronusVLA~\cite{li2025cronusvla} & 2 & Past frames & First-in, first-out queue & No & 8.73\,Hz vs. 3.09\,Hz (multi-frame baseline) & 70.9\% on SimplerEnv (absolute) \\
EfficientVLA~\cite{yang2025efficientvla} & 2 & Denoising steps & Fixed interval & Yes & 1.93$\times$ (full pipeline, with pruning) & $-0.6$ pt \\
VLA-Cache~\cite{xu2025vlacache} & 3 & Control steps & Rule (token change, attention) & Yes & Up to 1.7$\times$ (GPU latency) & Negligible \\
LAC~\cite{wei2026lac} & 3 & Control steps & Learned (optical flow) & No & 1.76$\times$ (wall clock) & $+1.9$ pt (LIBERO) \\
DySta~\cite{qiu2026sdvla} & 3 & Control steps & Learned gate & No & 2.26$\times$ / 1.70$\times$ (SimplerEnv / LIBERO) & $+4.9$ / $+0.7$ pt \\
REIS~\cite{lee2026reis} & 3, 5 & Control steps & Rule and KV-steered router & -- & 15.09$\times$ (execution velocity, avg.\ of 3 tasks) & $-3.73$ pt (avg.\ of 3 tasks) \\
Fast ECoT~\cite{duan2026fastecot} & 4 & Control steps & Regenerated each step from cached prefix & Yes & 2.3$\times$ sync, about 7$\times$ async (latency) & 73.3\% to 80.0\% \\
FlashVLA~\cite{tan2025flashvla} & 5 & Control steps & Rule (action, token stability) & Yes & 36.0\% lower latency (with token pruning) & $-0.7$ pt \\
RTC~\cite{black2025rtc} & 5 & Next chunk & Freeze executed prefix & Yes & Robust to 200\,ms added delay & -- (reports throughput) \\
ActionCache~\cite{oi2026actioncache} & 5 & Episodes, tasks & Similarity threshold & Yes & Up to 10.44$\times$ (action decoder) & 38.8\% to 40.9\% (no denoising) \\
AMS~\cite{zheng2025ams} & 2--5 & Episodes & Similarity lookup & Yes & 29--74\% shorter execution (second run) & 7--24$\times$ (repetitive tasks) \\
\bottomrule
\end{tabularx}
\end{table*}

\subsection{Execution: Computation, Coordination, and Closed-Loop Response}
\label{sec:review-execution}

We examine execution mechanisms through three research questions.

\begin{itemize}[leftmargin=*]
  \item \textbf{RQ-E1 --- Computation and waiting.}
  Which delays do execution mechanisms reduce, and which
  computations can be overlapped with ongoing action?

  \item \textbf{RQ-E2 --- Closed-loop response.}
  How do reductions in action waiting affect observation freshness
  and task performance, and what evidence shows whether the robot
  responds sooner to task-relevant changes?

  \item \textbf{RQ-E3 --- Deployment.}
  How does distributing computation across the robot and remote
  servers change what the controller must wait for and when new
  actions take effect?
\end{itemize}

Table~\ref{tab:execution-evidence} summarizes the reported outcomes
and the scope of the evidence for these questions.

\subsubsection{Reducing Computation and Action Waiting}

Fast ECoT provides a within-study comparison of sequential,
parallelized, and asynchronous execution. The method uses reasoning
from the preceding timestep to run multiple reasoning branches
concurrently and serves those branches through continuous batching.
On LIBERO, the reported mean per-step latency falls from 4,997\,ms
for ECoT to 2,156\,ms for Fast ECoT, then to 686\,ms for Fast ECoT
(Async). The first comparison captures the combined effect of
reasoning reuse, parallel generation, and batching. The comparison
between the two Fast ECoT variants shows the additional latency
reduction associated with asynchronous execution. Mean task success
is 80.0\% for the synchronous Fast ECoT variant and 77.5\% for its
asynchronous counterpart~\cite{duan2026fastecot}. A complementary
line of work targets action generation itself. Spec-VLA reports a 1.42$\times$ decoding speedup over its OpenVLA baseline under the evaluated settings, while PD-VLA
uses parallel decoding to generate action chunks. These approaches
reduce decoding work along the action-generation path. Their effect
on feedback timing also depends on how long the controller executes
a chunk before incorporating a new observation
\cite{wang2025specvlaspeculativedecodingvisionlanguageaction,song2026pdvlaacceleratingvisionlanguageactionmodel}.

\subsubsection{From Lower Latency to Closed-Loop Response}

The real-robot AutoEval comparison in Fast ECoT illustrates why
latency and task performance should be examined together. Moving from
synchronous to asynchronous Fast ECoT reduces reported latency from
2,105 to 790\,ms. The observed success rates fall from 30\% to 20\%
in Drawer and from 35\% to 25\% in Sink. These point estimates
describe the reported trials and leave the cause of the success-rate
differences unresolved~\cite{duan2026fastecot}. VLALagBench provides
a complementary controlled comparison. Under its analyzed execution
protocol, lazy asynchronous execution removes inference-induced
pauses while retaining the same average observation age as
synchronous execution. Its experiments further show that sensitivity
to inference delay varies with task and execution conditions
\cite{wen2026vlalagbenchunderstandingvlainference}. HiRT and RTC address different parts of
this problem. HiRT conditions a fast policy on current vision and
more slowly updated semantic features. RTC generates a new action
chunk during execution of the current one and accounts for actions
already committed at the handoff~\cite{zhang2024hirt,black2025rtc}.
Together, these studies motivate examining what information an
action uses and when the new action reaches the controller.

\subsubsection{Execution Across Device Boundaries}

REIS, CloudEdgeVLA, and ActECC illustrate three ways that deployment
changes the dependencies of the control loop. REIS evaluates an
onboard pipeline in which a verification cascade can preserve an
existing high-level decision. Its shared-planner comparison holds
the underlying planner and executor fixed while changing the
reasoning-invocation mechanism, so the results primarily support
the benefit of avoiding redundant full reasoning
\cite{lee2026reis}. CloudEdgeVLA lets the edge generate actions
from current local vision and previously received cloud features.
Under added round-trip delays of 400 and 1,000\,ms, its small
real-robot pilot reports dynamic-task success rates of 90\% and
70\%, respectively~\cite{peng2026latencytolerantcloudedgecollaborativevisionlanguageaction}. ActECC uses the
remaining usable duration of an action chunk to overlap execution
with cloud--edge replanning. Relative to fixed-length edge--cloud
execution, it reports reductions of 18.8--27.4\% in amortized
per-action latency and 31.3--45.1\% in cloud calls across its LIBERO
configurations~\cite{zheng2026acteccactionchunktemporal}. These evaluations support
different conclusions. REIS measures execution speed and decision
accuracy, CloudEdgeVLA tests task success under delayed features,
and ActECC reports update overhead and trajectory deviation.

\subsubsection{What we learn across execution mechanisms}
\label{sec:rev-exec-findings}
Three patterns stand out. Each answers one of our research questions and leads to a challenge in \Cref{sec:ch-execution}.

\paragraph{Finding E1. Shorter computation and less waiting are separate gains}
Fast ECoT's variants separate the two. Parallel generation with batching lowers per-step latency from 4,997 to 2,156\,ms, and asynchronous execution lowers it further to 686\,ms by removing the wait rather than the work~\cite{duan2026fastecot}. Spec-VLA and PD-VLA shorten decoding itself, but how much sooner new observations affect control also depends on how long a chunk runs before the next update~\cite{wang2025specvlaspeculativedecodingvisionlanguageaction,song2026pdvlaacceleratingvisionlanguageactionmodel}. This answers RQ-E1. Mechanisms act on different stages, so their gains should be reported per stage rather than as a single latency figure.

\paragraph{Finding E2. Less waiting does not by itself mean faster response}
Removing inference-induced pauses can leave average observation age unchanged~\cite{wen2026vlalagbenchunderstandingvlainference}, and Fast ECoT's asynchronous variant reports lower success than its synchronous one in both simulation and the reported real-robot trials~\cite{duan2026fastecot}. No reviewed study tracks a task-relevant change from its occurrence through update triggering and result availability to the first appropriate corrective action. This answers RQ-E2 only partially. The evidence covers latency, observation age, and success, but not whether a robot actually corrects its behavior sooner, or which stage limits that correction.

\paragraph{Finding E3. Deployment studies keep local control running on older remote information, and evaluate it differently}
CloudEdgeVLA combines current local vision with delayed cloud features, and ActECC continues the usable part of an existing chunk while replanning proceeds~\cite{peng2026latencytolerantcloudedgecollaborativevisionlanguageaction,zheng2026acteccactionchunktemporal}. REIS instead keeps the decision onboard and avoids redundant full reasoning~\cite{lee2026reis}. Their evaluations report execution speed and accuracy, success under added delay, and update overhead with trajectory deviation, respectively. This answers RQ-E3. Distribution changes what the controller waits for, but no study varies task disturbances and network delay together, so when local control is sufficient remains open.

\begin{table*}[t]
\centering
\small
\caption{Representative evidence on execution mechanisms and
closed-loop responsiveness. Results use the timing definitions
and baselines of their respective studies.}
\label{tab:execution-evidence}
\begin{tabular}{@{}p{0.16\textwidth}p{0.21\textwidth}
                p{0.29\textwidth}p{0.26\textwidth}@{}}
\hline
\textbf{Study} &
\textbf{Mechanism} &
\textbf{Reported evidence} &
\textbf{Scope of evidence} \\
\hline
Fast ECoT~\cite{duan2026fastecot} &
Parallel reasoning and asynchronous action generation &
LIBERO per-step latency: 2,156 to 686\,ms from synchronous to
asynchronous Fast ECoT. Mean success: 80.0\% to 77.5\%. &
Within-study variant comparison. The source paper's Table~I
reports per-step latency and success; its Table~III adds
real-robot evidence. \\
\hline
VLALagBench~\cite{wen2026vlalagbenchunderstandingvlainference} &
Controlled comparison of execution modes &
Lazy asynchronous execution removes inference-induced pauses
while preserving the same average observation age as synchronous
execution under the analyzed protocol. &
Distinguishes action continuity from observation freshness in
the benchmark's execution modes. \\
\hline
REIS~\cite{lee2026reis} &
Onboard verification and conditional full reasoning &
In real-world navigation, execution speed rises from 0.28 to
7.66\,cm/s, with reported episode accuracy of 0.680 and 0.641,
respectively. &
The comparison uses a shared planner and executor. Execution
speed is measured in distance per unit time. \\
\hline
CloudEdgeVLA~\cite{peng2026latencytolerantcloudedgecollaborativevisionlanguageaction} &
Delayed cloud features combined with current edge vision &
Dynamic-task success is 90\% at 400\,ms and 70\% at 1,000\,ms
of added round-trip delay. &
Small real-robot pilot with emulated network delays.
LIBERO delay experiments are reported separately. \\
\hline
ActECC~\cite{zheng2026acteccactionchunktemporal} &
Cloud--edge replanning overlapped with chunk execution &
18.8--27.4\% lower amortized per-action latency and
31.3--45.1\% fewer cloud calls relative to fixed-length
edge--cloud execution. &
LIBERO comparisons also report deviation from aligned
demonstration trajectories. The real-robot result is a
deployment case. \\
\hline
\end{tabular}
\end{table*}

\section{Open Challenges \& Future Directions}
\label{sec:open_challenges_n_future_directions}



\subsection{Toward Reliable, Freshness-Aware Inference Triggering}
\label{sec:ch-scheduling}

Each challenge below follows from a finding in \Cref{sec:rev-sched-findings}.

\paragraph{Reliable inference triggering through complementary signals (Findings S1 and S4)}
As discussed in \Cref{sec:rev-sched-obs,sec:rev-sched-action}, observation-driven and action-driven scheduling rely on different information sources, each with its own blind spot. Visual similarity captures changes in the environment, while action dynamics reflect the robot's recent execution behavior. A promising direction is to combine these complementary signals to estimate when expensive inference is necessary. However, signal fusion does not necessarily improve scheduling efficiency, as additional triggering conditions may increase unnecessary inference calls and computational overhead. Control theory offers a useful starting point. Event-triggered control updates a controller only when a state-dependent condition is violated, rather than periodically~\cite{tabuada2007eventtriggered}, and its analysis of the trade-off between update rate and closed-loop performance could inform triggering rules for robot inference.

Evaluating such approaches requires more than end-to-end latency, speedup, and task success. Future work could also measure critical-event detection delay, unnecessary inference calls, and the cost of computing the trigger itself (Finding~S4). A further challenge is defining when inference is genuinely necessary, since environmental changes do not always invalidate the current plan. Developing evaluation protocols that distinguish task-critical events from irrelevant changes would enable more reliable comparisons of scheduling strategies. Such protocols complement the time-to-corrective-action evaluation proposed in \Cref{sec:ch-execution}, which measures the full path from a change to the robot's response, by isolating the triggering stage.

\paragraph{Freshness-aware coordination under inference latency (Findings S1 and S2)}
As discussed in \Cref{sec:rev-sched-time,sec:rev-sched-unc}, multi-rate execution enables high-frequency robot control without blocking on slow reasoning, while maximum refresh intervals limit prolonged reuse of high-level context. However, neither mechanism guarantees that the context used during execution reflects the latest task-critical changes. Even newly completed inference may rely on observations captured before an environmental change.

A promising research direction is to coordinate inference scheduling with context freshness and execution deadlines. Future systems could track the age of reasoning outputs relative to their source observations, prioritize updates based on task urgency, and employ lightweight fallback policies while expensive inference is pending. The age-of-information metric from networked systems, which measures how old the latest received update is~\cite{kaul2012aoi}, offers a formal basis for such tracking, although robots additionally need to weigh how relevant an update is to the current action. Such mechanisms would need to balance computational overhead, responsiveness, and task performance rather than assuming that more frequent inference always produces more reliable execution. While \Cref{sec:ch-execution} studies how updated results take effect once available, the question here is when an update should be requested.

\paragraph{Bounded staleness and generalization of adaptive triggers (Findings S1 and S3)}
Adaptive triggers improve average success in the reported settings, but none of the reviewed methods bounds how long a task-critical change can go undetected, apart from fixed maximum refresh intervals~\cite{yang2026tud}. For deployment near people or fragile objects, the worst case may matter more than the average. A related concern applies to learned triggers. React's event estimator and RARRL's orchestration policy are trained on specific tasks and environments~\cite{wu2026react, liu2026rarrl}, and RARRL is evaluated only in abstract navigation. Future work could report worst-case detection delay alongside average success and evaluate learned triggers on events and environments absent from training.

\paragraph{Joint scheduling and multi-level reuse (Finding R6)}
Scheduling determines when expensive computation should run, while reuse determines which previously computed results can be retained. As reviewed in \Cref{sec:rev-sched-obs} and \Cref{sec:rev-reuse}, methods such as REIS and DySta already demonstrate partial coordination between adaptive invocation and cached state. Nevertheless, the cross-level analysis in \Cref{sec:rev-findings} (Finding~R6) shows that most approaches optimize reuse at a single representation level, often without reporting memory costs. \Cref{sec:ch-reuse} discusses how invalidation could propagate across reuse levels. From the scheduling side, this raises a broader research question: how can a robot jointly determine when to recompute and which representations to refresh under limited computation and memory budgets? One possible direction is a resource-aware coordinator that allocates refresh operations across visual tokens, model-internal states, high-level reasoning, and actions according to estimated task relevance and staleness. However, coordinating multiple reuse levels may itself incur substantial runtime and memory-management overhead, making end-to-end evaluation essential.

\subsection{Toward Coordinated, Safe, and Memory-Bounded Reuse}
\label{sec:ch-reuse}
 
Each challenge below follows from a finding in \Cref{sec:rev-findings}.
 
\paragraph{Principled staleness detection (Findings R1 and R3)}
Every strong reuse method guards against stale results, but each designs its
own guard for its own level, ranging from pixel thresholds to learned gates.
None of them estimates how wrong a reused value is likely to be. A natural
direction is to attach an uncertainty estimate to each stored value and
invalidate it when that uncertainty grows, for example as the robot approaches
contact with an object, which is exactly where Finding~R3 shows reuse becoming
less safe. Because invalidation triggers recomputation, such a signal would also
tell Scheduling methods when to run the expensive model. An open question is
whether a single staleness signal can serve every level.
 
\paragraph{Coordinated reuse across levels (Finding R6)}
If the input tokens are unchanged, the KV entries computed from them and the
reasoning built on those entries are probably still valid as well. Current
systems rarely exploit this chain, because each level decides on its own. A
coordinated design could treat the levels like a computer's memory hierarchy,
in which a change detected at one level invalidates the entries that depend on
it at higher levels. DySta takes a small step in this direction, since
refreshing its longer-lived static cache forces a refresh of its shorter-lived
one~\cite{qiu2026sdvla}. Open questions include how much such dependency
tracking costs and whether a change detected at the token level can safely
decide what to skip at every later stage.
 
\paragraph{Reasoning reuse beyond fixed templates (Finding R5)}
Fast ECoT works because embodied chain-of-thought fills the same fields at
every step~\cite{duan2026fastecot}. Free-form reasoning, as produced by
general-purpose language models, has no fixed fields to cache. Possible
directions include matching reasoning segments by meaning rather than by
position, or designing reasoning formats that are easy to cache by
construction. ECoT-Lite finds that test-time reasoning matters more on diverse
tasks than on narrow ones~\cite{chen2025ecotlite}, which suggests that reasoning
reuse will be needed most where it is hardest to do.
 
\paragraph{Reuse under continuous, proactive operation (Findings R3 and R6)}
Proactive robots run for long periods without resets and in changing
scenes, which is the regime where Finding~R3 shows
gains shrinking. Cross-episode retrieval, as in ActionCache and
AMS~\cite{oi2026actioncache, zheng2025ams}, points toward reuse that accumulates
over a robot's lifetime, but its memory cost grows with it. AMS reports
hundreds of megabytes of cached state per action step~\cite{zheng2025ams},
while embedded platforms such as the Jetson Orin NX share 8--16\,GB between the
CPU and GPU~\cite{lee2026reis}. AURA argues that a growing KV cache suits
datacenter serving but not a robot running one long episode, and it replaces
the cache with a fixed-size memory that is written only when an observation
would change the next action~\cite{chen2026aura}. Cache replacement also needs
rethinking. ActionCache finds that evicting the least frequently used entry
works better than evicting the least recently used one when capacity is small,
because widely reusable actions recur across tasks~\cite{oi2026actioncache}.
Deciding what to keep, and for how long, under a fixed memory budget remains
open.
 
\paragraph{Reuse as a source of robustness (Finding R2)}
Several methods report higher success with reuse than
without~\cite{liu2025ttfvla, duan2026fastecot, wei2026lac, qiu2026sdvla}, yet their
explanations differ and none is tested directly. Understanding when reuse acts
as helpful temporal smoothing and when it turns into harmful staleness could
turn reuse from an efficiency trick into a deliberate design tool. HiRT's
practice of training its policy on deliberately stale features suggests that
tolerance to reuse can be learned rather than only engineered~\cite{zhang2024hirt}.
 
\paragraph{Safety of reused actions (Level 5 review and Finding R1)}
Reused actions act directly on the physical world. Fast ECoT's robots stall
after a grasp when reasoning is never refreshed~\cite{duan2026fastecot}, and
naive averaging of overlapping action chunks triggers protective stops in
RTC's experiments~\cite{black2025rtc}. Future work could bound how long an
action may be reused, tying the bound to the robot's speed and its distance to
obstacles, and could verify reused actions with cheap checks before execution.
 
\paragraph{Shared evaluation (Finding R4)}
Reported gains are measured on different base models, benchmarks, and metrics,
and third-party re-evaluation can change the picture
substantially~\cite{qiu2026sdvla, yang2025efficientvla}. A shared protocol
should report end-to-end latency, task success, and cache memory on a fixed
base model and hardware platform. This echoes the call in the proactive
computing literature to report computational cost alongside task
performance~\cite{lee2026proactive}.
 
\subsection{Toward Adaptive Execution under Variable Delays}
\label{sec:ch-execution}

Each challenge below follows from a finding in \Cref{sec:rev-exec-findings}.

\paragraph{Measuring time to corrective action (Findings E1 and E2)}
Section~\ref{sec:review-execution} shows that per-step latency,
observation age, and task success capture different aspects of
execution. Fast ECoT reports lower per-step latency under
asynchronous execution, while VLALagBench shows that eliminating
inference-induced pauses can leave average observation age unchanged
under the analyzed execution protocol
\cite{duan2026fastecot,wen2026vlalagbenchunderstandingvlainference}. This raises a question for
systems that combine scheduling, reuse, and asynchronous execution:
after a task-relevant change, which stage determines when the robot
first executes an appropriate corrective action?

A controlled evaluation could introduce repeatable changes, such as
moving a target during a reach, and record when the change occurs,
when the system observes it, when it requests an update, when the
updated result becomes available, and when a corrective action
begins. Recording the observation and reasoning result used by each
action would help distinguish delayed triggering from continued use
of outdated information and delayed action handoff. The evaluation
could report both the distribution of correction times and the
fraction of trials in which a correction occurs within a
task-specific time window.

\paragraph{Coordinating updates and action handoff under variable delay (Finding E3)}
The deployment studies in Section~\ref{sec:review-execution}
illustrate two ways to maintain execution during a remote update.
CloudEdgeVLA generates actions from current local vision and the
latest available cloud features. ActECC continues executing the
usable portion of an existing action chunk while replanning
proceeds~\cite{peng2026latencytolerantcloudedgecollaborativevisionlanguageaction,zheng2026acteccactionchunktemporal}.
A question that follows from this comparison is when local control
can accommodate a change and when the controller needs a refreshed
high-level decision or an earlier replacement of the current
action chunk.

One direction is to vary task disturbances and update delays
independently in the same robot task. For example, an evaluation could
combine target displacements with controlled network jitter, then
compare refresh and handoff policies while holding the base model
and hardware fixed. Reporting task success, time to corrective
action, interruptions in motion, and remote update counts would
show the trade-off between continuing execution and requesting a
fresher result.

\section{Conclusion}
\label{sec:conclusion}
This survey examined how autonomous robotic systems can reduce redundant inference through complementary choices about when to compute, what to retain, and how to execute the remaining computation. Scheduling avoids unnecessary model invocations, reuse preserves
useful results at different stages of the inference pipeline, and
execution mechanisms organize the remaining computation, coordinate
it with ongoing actions, and determine where it runs. Together, these approaches show that robotic inference efficiency depends on the organization of the full perception-to-action pipeline as well as the speed of individual model operations.

Across the reviewed methods, a central challenge is determining when computational savings remain compatible with timely and reliable action. Cached representations and reasoning can reduce repeated work, but their usefulness changes with the environment and task. Execution mechanisms can shorten action generation or reduce
inference-induced pauses. Their effects on closed-loop responsiveness
also depend on the age of the information used for control and when
updated actions take effect. Reported speedups therefore require careful interpretation, particularly when studies use different models, hardware platforms, and measurement boundaries.

Future work should coordinate inference triggering, cache
invalidation, and action handoff around task relevance, information
freshness, and resource constraints. Alongside end-to-end latency,
task success, and memory use, evaluations should measure the time
from a task-relevant change to the execution of an appropriate
corrective action, under changing conditions and sustained operation. Such coordination is an important step toward making continuous, proactive robotic decision-making computationally sustainable.


\bibliographystyle{ACM-Reference-Format}
\bibliography{references}


\end{document}